\documentclass{article}
\usepackage[preprint]{icml2027}
\usepackage{amsmath,amssymb,amsthm,booktabs,microtype,hyperref}
\usepackage{xcolor}
\usepackage{pgfplots}
\pgfplotsset{compat=1.18}
\usetikzlibrary{arrows.meta, positioning, shapes.geometric, patterns, fit, backgrounds}
\graphicspath{{figures/}}
\hypersetup{hidelinks}
\newtheorem{proposition}{Proposition}

\newcommand{\fix}[1]{{\color{black}#1}}

\icmltitlerunning{When Do Activation Lookups Accelerate Verifiable Inference?}

\begin{document}
\twocolumn[
\icmltitle{When Do Activation Lookups Accelerate\texorpdfstring{\\}{ }Verifiable Transformer Inference?}

\begin{icmlauthorlist}
\icmlauthor{Yuntian Chen}{nwu}
\icmlauthor{Tianpei Lu}{zju}
\icmlauthor{Jingjuan Yu}{sxu}
\icmlauthor{Weiyuan Tong}{xtu}
\icmlauthor{Zhiying Shi}{nwu} 
\end{icmlauthorlist}

\icmlaffiliation{nwu}{Northwest University}
\icmlaffiliation{zju}{Zhejiang University}
\icmlaffiliation{xtu}{Xiangtan University}
\icmlaffiliation{sxu}{Shanxi University}

\icmlcorrespondingauthor{Tianpei Lu}{lutianpei@zju.edu.cn}

\icmlkeywords{verifiable inference, quantization, machine learning systems}
\vskip 0.3in
]
\printAffiliationsAndNotice{}

\begin{abstract}
An activation lookup can slow down a verifiable transformer when constructing its address or retrying an out-of-range request, outweighing the saved arithmetic. We fuse projection rescaling with address generation\fix{, pair exact lookups with finite-sample document-level risk calibration,} and isolate three costs in full proofs: address certification, document-level fallback and tensor padding. On in-domain vectors of 32,768 GPT-Neo activations, an exact GELU lookup that derives and certifies its address gives a $1.85\times$ warm BitZ speedup. On Stories15M at 128 tokens, fusion preserves the unfused 15-bit SiLU logits and gives $1.12\times$ first-request and $1.13\times$ warm speedups over native Atlas on 24 articles. On GPT-Neo at 16 tokens, exact GELU lookups on an identical graph layout yield paired warm speedups of $1.231\times$ with BitZ and $1.048\times$ with Akita on four articles. On DistilGPT2, 1,664 calibration-covered channels together trigger retries on all 24 held-out articles. Document-level risk calibration selects 368 channels that hit on all 24 fresh articles, but both matched timing intervals include parity. Holding GELU native and splitting padded projections instead yields $1.147\times$ first and $1.150\times$ warm speedups on eight DistilGPT2 articles at 128 tokens, preserving the complete integer output on all 24. \fix{Together, these results show that channel coverage, non-regression calibration, and physical tensor layout govern which operator-level savings survive in the complete prover.}
\end{abstract}

\section{Introduction}
A verifiable inference service must establish both which table entry it read and how the model produced the address. A projection followed by a pointwise activation is a common example. Quantizing its input can reduce the address width while introducing arithmetic, extra intermediate values and new openings. Operators priced separately can therefore give the wrong ordering for complete proofs. We study this effect with an executable public-model integrity prover.

We study three distinct sources of a measured speedup. Fusing a projection with its lookup removes a redundant range claim. Permuting channels can place an exactly representable subset into complete lookup tiles, but a single out-of-range value can force an entire request to retry. Splitting a padded projection can reduce the physical work even when all activations remain native. We isolate these effects with identical-table and identical-layout controls, charge the failed attempts, and validate the complete integer output against the native graph. We also measure numerical fidelity to the floating-point checkpoint on each article.

\fix{
\paragraph{Contributions.}
Rather than treating lookup arguments as an unconditionally faster drop-in for nonlinearities, we formulate exact graph rewrites and risk-controlled routing rules that guarantee bit-exact equivalence and prevent compilation regressions (Figure~\ref{fig:overview}):
\begin{itemize}
    \item \textbf{Fused projection-to-lookup rewrite (Section~\ref{sec:method}, Section~\ref{sec:rq1}).} We prove that Euclidean quotient fusion (Proposition~1) absorbs rescaling and address offset into a single packed range check while delegating address bounds to the dictionary read. Ablations across Stories15M, GPT-Neo, and two commitment backends (BitZ and Akita) show that removing explicit clamping, not merging divisions, drives end-to-end speedups.
    \item \textbf{Finite-sample document-level risk control (Section~\ref{sec:method}, Section~\ref{sec:rq2}).} Because a single out-of-range preactivation triggers a full-request retry (slowing naive DistilGPT2 lookups by up to $1.52\times$ on first requests), we adapt learn-then-test hypergeometric tail inversion to bound document-level fallback rates and demonstrate why matched-layout controls are essential to avoid misattributing channel-layout savings to lookups.
    \item \textbf{Minimal-width dyadic output tiling (Section~\ref{sec:method}, Section~\ref{sec:rq3}).} We characterize the minimal power-of-two physical width $M_k(V)$ for public vocabulary projections and prove empirically that eliminating padding across MLP and output projections yields fallback-free, bit-exact speedups ($1.11\times$--$1.15\times$ at 128 tokens) even when wide preactivation dynamic ranges preclude 16-bit lookups.
\end{itemize}
}

\paragraph{Relation to prior work.}
\citet{chen2024zkml} already choose gadgets and layouts for DistilGPT2 with a hardware-aware Halo2 cost model. Our experiment prices an integer lookup guard and dyadic public outputs under a multilinear tensor commitment scheme. \citet{khodaiemehr2026ziv} prove a different floating-point statement with correctly rounded dot products. Our equivalence targets the specified Q14 graph. \citet{qu2025zkgpt} fuse constraints around nonlinear layers. \citet{benno2026joltatlas} use lookup-based tensor verification and reduce lookup sizes. \citet{jo2026separation} relate the work of a Shout-style read to its address representation and report a bit-exact address-width reduction in Jolt Atlas. Our ablation holds dictionary width fixed and changes how the preceding projection proves its address. \citet{yoon2026bits} study the interaction of lookup precision and model quality and report that end-to-end savings need not scale with table size. We examine one concrete projection boundary. Our comparisons hold the activation table and integer outputs fixed between address implementations and measure which costs move in the complete prover. Hardware and privacy settings differ across these systems, so we report speedups only within the same implementation and machine.

\section{Method: A projection-to-lookup rewrite}\label{sec:method}
\input{figures/overview_mechanism}
Let $A$ be a signed integer dot product, $S=2^{14}$ the model denominator, $D=2^s$ the grid step, and $H=2^{b-1}$ half the dictionary size for an address of $b$ bits. The midpoint experiments use $b=15$, and the exact follow-up also uses $b=16$. \fix{Figure~\ref{fig:overview} summarizes our projection-to-lookup constraint fusion and physical layout rewrites.} Native projection rescaling gives $x=\lfloor A/S\rfloor$. The saturating midpoint computation is
\begin{align}
q &= \lfloor x/D\rfloor,\quad a=\min(2H-1,\max(0,q+H)),\\
y &= T[a],\quad T[j]=f_{\mathrm{native}}((j-H)D+\lfloor D/2\rfloor).
\end{align}
Here $f_{\mathrm{native}}$ is the backend's integer SiLU or tanh-form GELU. We generate the public dictionary offline and check its pinned digest and header on load. The original lowering proves the integer division, computes the clipped address with arithmetic and ReLUs, and proves a 15-bit read using chunked one-hot addresses.

\begin{proposition}
For positive $S,D$, the Euclidean quotient of $A$ by $SD$ equals $q$. Any address $a$ satisfying $0\le a<2H$ and the constraints
\begin{equation}
 A=(a-H)SD+r,\qquad 0\le r<SD
\end{equation}
uniquely selects the unsaturated midpoint output $y=T[a]$. For $D=1$ the result equals the native integer activation on every represented input.
\end{proposition}
\begin{proof}
Write $A=Sx+u$ and $x=Dq+v$ with $0\le u<S$ and $0\le v<D$. Then $A=SDq+Sv+u$, where $0\le Sv+u<SD$. Uniqueness of the Euclidean quotient gives the identity for either sign of $A$. Inside the domain the original clamp is the identity. At unit step the midpoint is exactly $x$.
\end{proof}
The projection sumcheck binds the accumulator to the quotient expression. Packed range checks bound $r$. The verifier's schedule requires the address to be consumed only by the scalar read from a public dictionary of exactly $2H$ rows. This consumer supplies the address bound. The equality is over integers when both sides have magnitude less than half the field modulus, with no accumulator overflow. Our graphs use the backend's signed 64-bit accumulators, fixed public weights and supported scale. The verifier authenticates the chosen graph and dictionary.

\paragraph{Separating two changes.}
The \emph{round-only} variant proves a signed quotient directly from $A$ with one remainder, range-checks that quotient and retains the explicit clamp. The \emph{full} variant folds the address offset into the quotient and uses the read's address bound. A request outside the full variant's domain is retried with the original saturating graph. No measured uniform-grid test request took this branch. Each trusted graph has its own verification parameters. The comparison between the last two variants measures removing the explicit clamp, signed-quotient bound and separate offset together. Isolating each removed node would require additional ablations.

\paragraph{An exact specialization.}
When $D=1$, a trusted compiler can replace any subset of eligible activations. At a successful lookup the induction hypothesis gives the same projection operands as native execution, and the proposition gives the same activation output. Unselected layers retain their native computation. On a domain miss, proving the native graph for the entire input preserves this equality. Calibration chooses where to attempt the specialization and therefore affects time. Equality of accepted integer outputs follows from the runtime guard, table semantics and trusted graph choice.

\paragraph{When a guarded proof saves time.}
Let $p$ be the probability of a domain miss. Compare guarded time $G$ and native time $N$ on the same request. Define $g=\mathbb{E}[N-G\mid\mathrm{hit}]$ and $c=\mathbb{E}[G-N\mid\mathrm{miss}]$. The expected saving is $(1-p)g-pc$. When $g,c>0$, the guarded implementation reduces mean time precisely for $p<g/(g+c)$. This criterion applies separately to first and warm requests. The paired medians below describe observed latency. Estimating this mean-time threshold requires representative misses as well as hits.

\paragraph{Partial GELU coverage.}
A permutation of feed-forward channels commutes with a componentwise activation. We apply the same permutation to the first projection's columns and bias entries, and to the second projection's rows. Tile boundaries separate output channels of the first projection. Each dot product retains its full reduction dimension and its original rounding point. For the down projection, the inputs and weight rows undergo the same permutation before a single reduction and rescale. Thus every logical integer output agrees with the original graph, provided the integer reductions stay within accumulator range. For guarded tiles, the unit-step lookup additionally enforces the proposition above. A failed lookup retries the same permuted graph with native activations.
We group eligible channels within each layer, retain multiples of 16, and lower adjacent groups of the same kind in power-of-two widths. All channel and weight permutations are offline. The prover still pays for every split projection, activation, concatenation and guard. A matched graph uses exactly the same tiles and biases with the native activation at every site.

\paragraph{Dyadic output projections.}
The final logits are public in our setting. We also consider a separate optimization for this large, unguarded projection. For a vocabulary of width $V$, define the minimum physical width obtainable with at most $k$ power-of-two output tensors by
\[
 M_k(V)=\min\{m\ge V:\ \operatorname{popcount}(m)\le k\}.
\]
Indeed, binary carries reduce any sum of at most $k$ powers of two to at most $k$ one bits. Conversely the binary expansion of an admissible $m$ supplies its tiles. Starting at $V$, rounding up by the value of the lowest set bit until at most $k$ remain attains the minimum: every integer strictly between the old and new values retains all previous one bits. The bound concerns physical output cells. Proving time additionally depends on commitments, the number of subgraphs and verification work.

We choose the smallest $k$ with at most 2\% excess extent. For $V=50{,}257$ this yields widths 32,768, 16,384 and 2,048, totaling 51,200 instead of 65,536. Each column still computes its original dot product and rounding. The public verifier checks one proof binding the ordered output tensors. The BitZ implementation seeds one opening per distinct public output. Repeated references to a node must report identical tensors. This changes the upstream BitZ transcript for multi-output graphs and preserves its encoding for single-output graphs. In each measured tiled process we independently change each public tile and check that verification rejects. The adapter checks the 943 zero entries per token in the final tile and reconstructs the original padded row, including the remaining fixed zeros. The application receives the same logits in vocabulary order. Timings include reassembly on both the first and warm paths. A separate control computes the same tiles and concatenates them inside the proof.
\paragraph{Calibrating a document-level fallback budget.}
To assess selective GELU coverage we freeze six nested channel masks using the extrema of the original calibration sample. An event for a mask is one document with any out-of-range value in any selected channel at any token. We sample $n=128$ distinct documents uniformly without replacement from the eligible validation population of size $N$. For $x$ events, our upper bound on the number of affected documents is the largest $K$ with
\[
 \Pr\{X\le x\mid X\sim\mathrm{Hypergeom}(N,K,n)\}\ge .05/6.
\]
Following the learn-then-test principle \citep{angelopoulos2021learn}, we keep the candidate masks fixed before sampling. Inverting the tail gives a conservative one-sided bound for each fixed mask. A union bound covers all six, allowing selection of the largest mask with upper fraction at most 10\%. The 10\% threshold is a reliability budget. Its relationship to a latency gain depends on the hit saving and retry penalty above. The bound applies to the enumerated validation population. A separately sampled test set measures transfer. Runtime guards preserve exactness even if article statistics change.

\section{Experimental design}
\fix{We evaluate three autoregressive transformer architectures spanning 1M--81.9M parameters at sequence lengths up to 128 tokens, reflecting the practical runtime frontier of executable full-model polynomial-commitment provers where a single DistilGPT2 forward proof exceeds $12\,\text{s}$ \citep{chen2024zkml,benno2026joltatlas}. Crucially, the failure mechanism we expose—wider preactivation dynamic ranges triggering document-level fallback—intensifies with model width and sequence length, making these models directly informative for larger deployments.}
\paragraph{Primary study.}
Stories15M uses a SiLU-gated feed-forward block. We freeze the midpoint grid using 16 WikiText-2 validation articles \citep{merity2016pointer}. The 24 held-out articles use the same prefix at both lengths, with 64 or 128 tokens. The error criterion is per article: the LUT's mean squared error (MSE) on all unpadded logits must be at most $1.05$ times native MSE, both against the original float32 model. This is a relative numerical fidelity criterion. We time native, saturating lookup and full fusion on all 24 articles with counterbalanced orders. Six preselected articles also receive reversed-order repeats. For the new round-only ablation, we remeasure all four methods on those six articles. These six are historical inputs.
\paragraph{Independent transfer.}
We use the released GPT-Neo TinyStories-1M checkpoint \citep{eldan2023tinystories}, which has 3,745,984 distinct parameters including its embeddings. Its eight transformer blocks use layer normalization, learned position embeddings, attention and tanh-form GELU. We draw 12 CNN/DailyMail 3.0.0 validation articles and 24 separate test articles \citep{see2017pointer}. At each length, validation selects the power-of-two step from 1 through 64 minimizing the maximum article MSE ratio. We freeze the choice before test scoring. Timing uses the first ten randomly sampled test IDs, with counterbalanced method order. All 24 articles contribute to MSE and next-token cross-entropy. Each window contributes $L-1$ predictions, with no padding, generated tokens or article boundary crossings. We use the exponential of pooled mean cross-entropy for perplexity.
\paragraph{Biased projections.}
GPT-Neo's GELU projection includes a learned bias. To apply the same two-input contraction we augment its input with a constant one and zero padding. The matching weights add exactly the bias in accumulator units. We include ordinary native inference and native inference on this augmented graph as separate controls. LUT ablations use the same augmented graph. We compare both exports with the original Hugging Face float32 implementation and check their native integer logits against each other on the transfer panel. Across the primary calibration and test windows the largest float32 export discrepancy is $2.76\times10^{-4}$ in absolute logit value (rounded up), with per-article MSE below $1.05\times10^{-10}$.
\paragraph{Timing and integrity.}
We use the Atlas BitZ backend (revision 637cad5 with our graph and verifier changes) on one Apple M5 Pro with 15 physical cores, 24 GiB of memory and macOS 26.6.2. Each prover uses two Rayon workers. First-request time starts with reading a tokenized input in a new process and ends after the first successful verification and any public-output reconstruction. It includes model import, checked table load, preprocessing and any failed attempt. Warm time covers fresh model execution and proof generation with reused parameters. The warm proof is separately verified. OS file caches are uncontrolled. Offline exports, tokenization and post-verification audits are excluded. We report medians in seconds and medians of within-article time ratios. Intervals resample whole articles 5,000 times. Timings for the diagnostics below were collected separately from uninstrumented performance measurements.

\section{Results}\label{sec:results}
\fix{We structure our evaluation around three research questions corresponding to the three prover cost drivers: \textbf{RQ1} quantifies address-certification overhead and isolates where fusion savings originate across models and commitment backends (Section~\ref{sec:rq1}); \textbf{RQ2} tests domain coverage, document-level fallback risk, and finite-sample risk calibration on a larger model (Section~\ref{sec:rq2}); and \textbf{RQ3} separates tensor-padding savings from activation-lookup savings via matched-layout controls (Section~\ref{sec:rq3}).}

\subsection{\fix{RQ1: Address Certification and Fusion Overhead}}\label{sec:rq1}

\fix{\noindent\textbf{Takeaway.} \emph{Standalone activation lookups achieve $1.85\times$--$2.09\times$ warm BitZ speedups even when certifying their own addresses, yet unfused lookups slow down complete proofs by inflating whole-model range checks and commitments. Fusing rescaling with the lookup recovers end-to-end speedups across Stories15M, GPT-Neo, and both commitment backends (BitZ and Akita), primarily by removing explicit clamping and signed-quotient bounds.}}

\paragraph{What does address certification cost on in-domain activations?}
We compare native activation, a lookup from a supplied public address (Indexed), and a lookup that derives the address from the raw Q14 input and proves it lies in the table (Bounded). All first-layer vectors from the eight historical articles per model fit their respective grids. At 32,768 elements the GPT-Neo GELU outputs match native pointwise. BitZ warm speedups are $1.99\times$ for Indexed and $1.85\times$ for Bounded (Table~\ref{tab:op-main}). The bounded proof is faster on all eight articles, with a paired 95\% interval of $[1.56,2.67]$. Its Akita speedup is $1.18\times$. The complete GPT-Neo graph at 128 tokens gives a paired warm speedup of $1.035\times$. At the same vector size, the bounded 15-bit Stories15M SiLU approximation gives $2.09\times$ on BitZ and $0.84\times$ on Akita, relative to native SiLU on the original inputs. Appendix~\ref{sec:op-appendix} gives numerical errors, absolute timings and a same-function SiLU comparison.

\begin{table}[t]\centering
\small
\setlength{\tabcolsep}{6.6pt}
\caption{Isolated activation proofs on in-domain first-layer inputs. Native gives warm BitZ proof time (ms). Speedups are paired against native. Indexed takes a supplied address. Bounded derives the address from the raw input and proves it lies in the table. SiLU 15 uses midpoint approximation.}\label{tab:op-main}
\begin{tabular}{lrrrr}\toprule
Function & Elements & Native & Indexed & Bounded \\ \midrule
GELU 16 & 256 & 24.7 & 2.03 & 1.68 \\
GELU 16 & 4,096 & 35.7 & 2.15 & 1.28 \\
GELU 16 & 32,768 & 93.6 & 1.99 & 1.85 \\
SiLU 15 & 256 & 37.4 & 3.82 & 3.00 \\
SiLU 15 & 4,096 & 47.6 & 3.20 & 2.24 \\
SiLU 15 & 32,768 & 98.9 & 2.39 & 2.09 \\
\bottomrule\end{tabular}\end{table}

\paragraph{Why the unfused table loses and where fusion saves work.}
On 24 Stories15M articles at 128 tokens, mean traced warm time rises from 5.511 to 5.976 seconds \fix{under unfused saturating lookup (Table~\ref{tab:stories-medians})}. The new address calculation occupies 188 ms and the dictionary read occupies 36 ms. Together they take less than the removed native SiLU work (259 ms). Whole-model range-check time increases by 142 ms, and shared commitments and reduced openings increase by 383 ms. The remaining difference includes model execution, overlapping operators and other work. We assign overlapping spans once in wall time. Shared-phase differences are paired whole-model measurements. Assigning their entire duration to one lookup would overstate its cost.

\fix{Fusing projection rescaling with the lookup eliminates these global penalties.} At 64 tokens on Stories15M, all 24 articles pass the error gate, with a worst increase of 0.76\% in MSE; at 128 tokens the worst increase is 0.60\%. The largest source of structural savings appears in the longer graph: the original LUT has 21,729,536 range-claim elements and 377 commitments, versus 17,797,376 and 272 after fusion. The paired 95\% intervals for first and warm speedup at 128 tokens are $[1.107,1.146]$ and $[1.111,1.164]$ \fix{(Table~\ref{tab:stories-medians})}.

\begin{table}[t]
\centering
\small
\caption{Historical Stories15M medians in seconds across 24 articles. First includes initialization and verification.}\label{tab:stories-medians}
\begin{tabular}{rlrr}\toprule
Tokens & Method & First & Warm \\ \midrule
64 & Native & 3.174 & 2.701 \\
64 & Saturating LUT & 3.288 & 2.833 \\
64 & Full fusion & 2.560 & 2.103 \\
128 & Native & 5.953 & 5.465 \\
128 & Saturating LUT & 6.466 & 5.963 \\
128 & Full fusion & 5.273 & 4.832 \\
\bottomrule\end{tabular}
\end{table}

\begin{table*}[t]
\centering\small
\caption{Uninstrumented ablation medians in seconds. Within a row, every method runs on the same inputs: six historical Stories15M articles or ten new GPT-Neo news articles. The extra native control uses the augmented bias projection.}\label{tab:ablation}
\begin{tabular}{lrlrrrrr}\toprule
Model & Tokens & Time & Native & Matched native & Saturating LUT & Round only & Fused \\ \midrule
Stories15M & 64 & First & 3.221 & -- & 3.316 & 3.246 & 2.471 \\
Stories15M & 64 & Warm & 2.807 & -- & 2.880 & 2.724 & 2.025 \\
GPT-Neo & 64 & First & 2.424 & 2.314 & 2.613 & 2.608 & 2.034 \\
GPT-Neo & 64 & Warm & 2.182 & 2.094 & 2.368 & 2.359 & 1.810 \\
Stories15M & 128 & First & 5.787 & -- & 6.263 & 6.178 & 5.200 \\
Stories15M & 128 & Warm & 5.346 & -- & 5.816 & 5.708 & 4.747 \\
GPT-Neo & 128 & First & 5.561 & 5.724 & 5.616 & 5.625 & 5.421 \\
GPT-Neo & 128 & Warm & 5.283 & 5.403 & 5.353 & 5.379 & 5.190 \\
\bottomrule\end{tabular}
\end{table*}

\paragraph{What the ablation identifies.}
\fix{Table~\ref{tab:ablation} separates division merging from clamp removal.} At 128 tokens on Stories15M, combining rounding alone gives a paired warm speedup of 1.019 [1.001, 1.034] over the saturating lookup. Removing the remaining clamp and using the address bound gives 1.205 [1.155, 1.267] over round-only. At 128 tokens on GPT-Neo, combining rounding alone gives a paired warm speedup of 0.998 [0.954, 1.021] over the saturating lookup. Removing the remaining clamp and using the address bound gives 1.043 [0.993, 1.063] over round-only. These contrasts use identical integer outputs and include initialization only in the first-request columns.

\begin{figure}[t]\centering
\begin{tikzpicture}
\begin{axis}[width=\columnwidth,height=4cm,xlabel={Article rank within each series},ylabel={LUT / native MSE},xmin=1,xmax=24,legend style={font=\scriptsize,draw=none},legend columns=2,legend pos=north west,tick label style={font=\scriptsize},label style={font=\footnotesize}]
\addplot[blue!70!black,solid,thick,no marks] coordinates {(1,0.976779) (2,0.983234) (3,0.985492) (4,0.986725) (5,0.987518) (6,0.992746) (7,0.992761) (8,0.993408) (9,0.993642) (10,0.993703) (11,0.995412) (12,0.995532) (13,0.995551) (14,0.995980) (15,0.996098) (16,0.997994) (17,1.000001) (18,1.000047) (19,1.001030) (20,1.001086) (21,1.001305) (22,1.003686) (23,1.006842) (24,1.007557)};\addlegendentry{Stories 64}
\addplot[red!70!black,solid,thick,no marks] coordinates {(1,0.901034) (2,0.903049) (3,0.922396) (4,0.925956) (5,0.951011) (6,0.980529) (7,0.999543) (8,1.004319) (9,1.008981) (10,1.011576) (11,1.020489) (12,1.022162) (13,1.030257) (14,1.042495) (15,1.047037) (16,1.051443) (17,1.054495) (18,1.055124) (19,1.065176) (20,1.070479) (21,1.072097) (22,1.102549) (23,1.113650) (24,1.170547)};\addlegendentry{Neo 64}
\addplot[blue!70!black,dashed,thick,no marks] coordinates {(1,0.984914) (2,0.985502) (3,0.989771) (4,0.990242) (5,0.992686) (6,0.992920) (7,0.994521) (8,0.994696) (9,0.995107) (10,0.995371) (11,0.995406) (12,0.995700) (13,0.995815) (14,0.995863) (15,0.997512) (16,0.997912) (17,0.998502) (18,0.998598) (19,0.998602) (20,0.998897) (21,1.002880) (22,1.003155) (23,1.004927) (24,1.005969)};\addlegendentry{Stories 128}
\addplot[red!70!black,dashed,thick,no marks] coordinates {(1,0.947022) (2,0.956819) (3,0.957146) (4,0.959232) (5,0.959938) (6,0.973455) (7,0.987840) (8,0.988560) (9,0.988731) (10,1.008419) (11,1.010506) (12,1.019257) (13,1.026379) (14,1.033703) (15,1.035463) (16,1.036676) (17,1.040718) (18,1.041742) (19,1.051754) (20,1.054236) (21,1.056610) (22,1.061397) (23,1.063766) (24,1.111732)};\addlegendentry{Neo 128}
\addplot[black,densely dotted,forget plot] coordinates {(1,1.05) (24,1.05)};
\end{axis}\end{tikzpicture}
\caption{Per-article distortion ratios sorted separately for each model and length. The dotted line is the 1.05 gate.}\label{fig:ratios}
\end{figure}
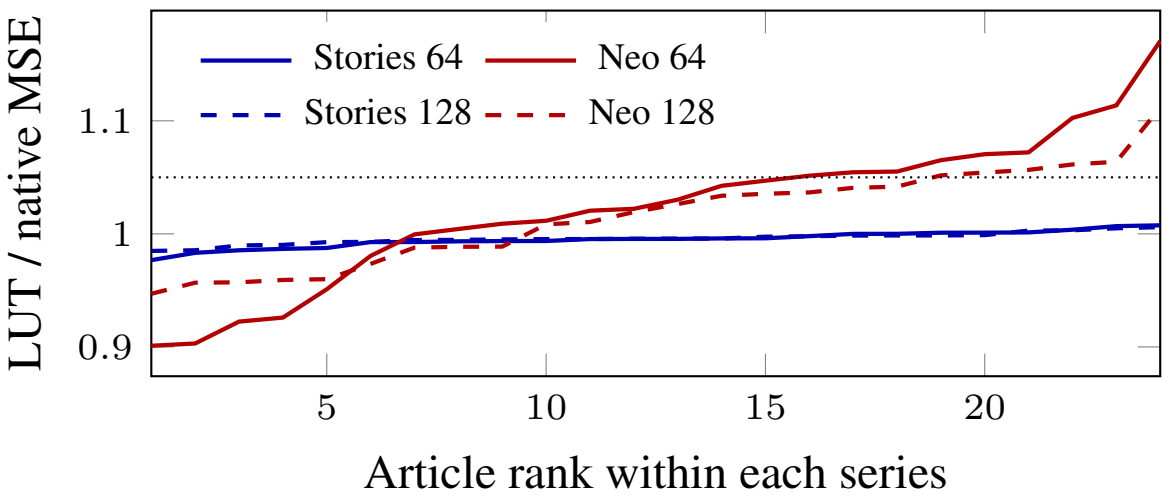

\paragraph{Transfer to GPT-Neo: uniform grids versus exact 16-bit specialization.}
On GPT-Neo, validation selected uniform step 2 at both lengths, yet even the best grid passed only 11 of 12 validation articles. On the independent test panel, all LUT ablations give identical integer logits, and the two native layouts agree. The paired first/warm speedups of full fusion relative to ordinary native are 1.20/1.23 at 64 and 1.02/1.03 at 128 tokens (128-token intervals [0.98, 1.08] and [0.97, 1.09]). Average language loss and the worst individual article answer different questions: Figure~\ref{fig:ratios} shows why a small pooled change cannot establish the article gate.

\fix{To eliminate approximation error altogether, we evaluate guarded unit-grid specialization ($D=1$) on disjoint news panels.} Enabling a layer only when every calibration preactivation fits the signed unit grid, no layer qualifies at 15 bits (dispatching ordinary native inference; a forced calibration miss verified exact whole-request retry). Expanding the public table to 16 bits (65,536 entries, offset 32,768) covers all eight layers on calibration and achieves 0/24 retries with identical logits on a fresh 24-article panel (Table~\ref{tab:neo-exact}). On the initial ten-article subset, paired first/warm speedups against ordinary native are 1.095 [1.031, 1.355] and 1.122 [1.042, 1.471] at 64 tokens, and 1.045 [0.978, 1.085] and 1.032 [0.972, 1.094] at 128 tokens; median serialized first-proof sizes change from 1.357 to 1.617 MB at 64 tokens and from 1.662 to 1.660 MB at 128 tokens.

Retiming all 24 articles in two order-balanced rounds at 128 tokens yields exact agreement across all 50,257 vocabulary entries in all 48 pairs, with paired first and warm speedups of $1.024\times$ (CI includes parity) and $1.035\times$ (lower 95\% endpoint $1.001$). \fix{Diagnostic profiling (Appendix~\ref{sec:repeat}) shows why longer-context intervals remain wide: BitZ's projection phase searches for a transcript-dependent proof-of-work nonce, and stored nonce differences correlate strongly with warm-time differences across all 24 articles (Pearson $r=0.943$).}

\begin{table}[t]
\centering\small
\setlength{\tabcolsep}{10.0pt}
\caption{Guarded 16-bit GELU on the third news panel. Median seconds for ten paired articles. At 64 tokens, 8/8 layers are eligible, 24/24 articles have identical logits and 0/24 requests retry. At 128 tokens, 8/8 layers are eligible, 24/24 articles have identical logits and 0/24 requests retry.}\label{tab:neo-exact}
\begin{tabular}{rlrr}\toprule
Tokens & Method & First & Warm \\ \midrule
64 & Native & 2.534 & 2.282 \\
64 & Exact LUT & 2.201 & 1.949 \\
128 & Native & 5.920 & 5.643 \\
128 & Exact LUT & 5.702 & 5.410 \\
\bottomrule\end{tabular}
\end{table}

\paragraph{Consistency across commitment backends (BitZ vs.\ Akita).}
We repeat the 16-token GPT-Neo experiment on the CPU implementations of BitZ and Akita with the same token IDs, checkpoint and signed unit table (all eight GELU sites qualify on twelve original validation articles; Akita runtime sets a prespecified budget of four articles with two counterbalanced rounds). Because ordinary and exact graphs differ in their treatment of the learned projection bias, we additionally run a prespecified matched comparison holding the bias-folded graph fixed and changing only the activation lowering.

Against ordinary execution, paired first and warm speedups are $1.121$ and $1.189$ on BitZ, and $1.063$ and $1.045$ on Akita. With the identical bias-folded layout, BitZ gives $1.137$ and $1.231$ and Akita gives $1.048$ and $1.048$ (Table~\ref{tab:pcs-transfer}). All four article-level ratios favor exact on both endpoints for each matched backend, with Akita bootstrap intervals $[1.038,1.075]$ and $[1.039,1.063]$, while proof size decreases on both backends. Across both comparisons, 128 first and warm proofs verify and all padded integer logits match.

\begin{table}[t]\centering
\small
\setlength{\tabcolsep}{5.8pt}
\caption{CPU commitment comparison on four 16-token GPT-Neo articles, two rounds each. Times are control/exact medians in seconds. Each control has a newly timed exact partner. Size is the difference of median proof sizes (exact minus control), in decimal kB.}\label{tab:pcs-transfer}
\begin{tabular}{lrrr}\toprule
Backend / control & First (s) & Warm (s) & Size (kB) \\ \midrule
BitZ / ordinary & 0.74/0.66 & 0.55/0.47 & -1.6 \\
BitZ / matched & 0.88/0.78 & 0.70/0.57 & -2.5 \\
Akita / ordinary & 12.30/11.59 & 9.86/9.45 & -73.4 \\
Akita / matched & 14.73/13.92 & 12.07/11.48 & -74.3 \\
\bottomrule\end{tabular}\end{table}

\subsection{\fix{RQ2: Domain Coverage, Risk Calibration, and Fallback}}\label{sec:rq2}

\fix{\noindent\textbf{Takeaway.} \emph{On DistilGPT2 (81.9M parameters), preactivation spans exceed 16 bits, causing both whole-layer and calibration-covered partial lookups to retry on held-out documents and underperform native execution. Finite-sample document-level risk calibration restores a $100\%$ hit rate on a conservative $2.0\%$ channel subset, yet against an identical physical layout the lookup yields no statistically reliable gain—revealing how uncalibrated comparisons can misattribute tiling speedups to lookups.}}

\paragraph{Whole-layer coverage breakdown and prospective selection.}
Before timing DistilGPT2 \citep{distilgpt2card}, we froze a selection rule using twelve validation articles per length ($15.1$, $21.5$, and $30.9\,\text{s}$ offline calibration): it enables only complete GELU layers fitting the signed 16-bit grid while reducing range-check work without increasing padded BitZ column count or matrix area (Appendix~\ref{sec:reproducing}). Even with an optimally shifted contiguous unit grid, DistilGPT2's six layers require 18--21 address bits: on 128-token calibration traces, 3,022,952 of 28,311,552 logical GELU inputs (10.68\%) fall outside the signed 16-bit domain.

Consequently, all three lengths select native execution, whereas an \emph{Attempt all} route falls back on every held-out article (72/72 article--length combinations, matching every logical integer logit; 96 verified proofs). Relative to always attempting fusion, the native policy achieves paired first-request speedups of $1.52\times$ ($[1.47,1.57]$), $1.19\times$ ($[1.18,1.26]$), and $1.12\times$ ($[1.05,1.18]$) at 16, 64, and 128 tokens (Table~\ref{tab:distil-policy}), while warm intervals include parity and fallback adds 944--1,184 bytes to the outer protocol and opening-reduction section.

\begin{table}[t]
\centering
\small
\setlength{\tabcolsep}{8.8pt}
\caption{Prospective DistilGPT2 test. First includes initialization through verification. Warm measures proof generation. Medians summarize four paired articles with two counterbalanced rounds. MB uses decimal units.}
\label{tab:distil-policy}
\begin{tabular}{rlrrr}\toprule
Tokens & Route & First (s) & Warm (s) & MB \\ \midrule
16 & Native & 2.67 & 1.47 & 1.277 \\
16 & Attempt all & 4.06 & 1.48 & 1.278 \\
64 & Native & 6.86 & 5.65 & 1.654 \\
64 & Attempt all & 8.24 & 5.63 & 1.655 \\
128 & Native & 13.61 & 12.52 & 1.697 \\
128 & Attempt all & 15.40 & 12.61 & 1.698 \\
\bottomrule\end{tabular}
\end{table}

\paragraph{Partial-channel permutation and matched GELU controls.}
Across the six DistilGPT2 layers, 1,726 of 18,432 channels stay in range throughout 128-token calibration, yet none of the 1,152 aligned 16-channel blocks do. Offline within-layer channel permutation groups covered channels into 104 complete blocks (1,664 channels), saving 212,992 range-claim cells on a hit (34,121,600 to 33,908,608, one cell per selected channel per token). However, document-level miss risk compounds across tokens and channels: on 24 held-out test articles, the 1,664-channel mask retries on all 24 documents (0/24 hits; Table~\ref{tab:packed-ablation}), slowing first-request proving to $0.898\times$ ($[0.835,0.932]$; 15.44 vs.\ 13.67 seconds for matched native, both emitting 1,736,633-byte proofs) and warm proving to $0.979\times$ ($[0.970,1.029]$). Requiring a 25\% calibration margin retains 640 channels and restores 12/24 hits, but both matched speedup intervals still include parity (Table~\ref{tab:packed-ablation}). Full padded logits match ordinary execution on all 24 articles, including every fallback.

\begin{table}[!t]
\centering
\small
\setlength{\tabcolsep}{4.0pt}
\caption{Exact GELU lookup on DistilGPT2 at 128 tokens. The comparator proves native GELU on the identical permuted graph for each candidate. The two rows use all calibration-covered channels in complete blocks, or require a 25\% range margin, respectively. Hits count test articles completing without fallback. Four articles receive two timed rounds.}
\label{tab:packed-ablation}
\begin{tabular}{crrr}\toprule
Channels & Hits & First speedup [95\%] & Warm speedup [95\%] \\ \midrule
1,664 & 0/24 & 0.898 [0.835, 0.932] & 0.979 [0.970, 1.029] \\
640 & 12/24 & 0.913 [0.821, 1.129] & 0.994 [0.949, 1.101] \\
\bottomrule
\end{tabular}
\end{table}

\begin{figure}[t]\centering\begin{tikzpicture}
\begin{axis}[width=\columnwidth,height=4.8cm,xmin=-.2,xmax=5.2,ymin=-3,ymax=103,
xlabel={Selected channels at 128 tokens},ylabel={Documents with a miss (\%)},
xtick={0,1,2,3,4,5},xticklabels={16,96,368,640,976,1664},
ytick={0,25,50,75,100},tick label style={font=\scriptsize},label style={font=\footnotesize},
legend style={at={(0.03,.97)},anchor=north west,font=\scriptsize,draw=none,fill=white},
legend cell align=left]
\addplot[gray,densely dashed,forget plot] coordinates {(-.2,10)(5.2,10)};
\addplot[orange!85!black,mark=triangle*,thick] coordinates {(0,3.648) (1,3.648) (2,3.648) (3,58.487) (4,99.670) (5,100.000)};\addlegendentry{Simultaneous upper bound}
\addplot[blue!65!black,mark=*,thick] coordinates {(0,0.000) (1,0.000) (2,0.000) (3,47.656) (4,97.656) (5,100.000)};\addlegendentry{Validation frequency}
\addplot[black,only marks,mark=x,mark size=4pt,very thick] coordinates {(2,0.000)};\addlegendentry{Fresh test, selected mask}
\end{axis}\end{tikzpicture}
\caption{Document-level fallback risk on DistilGPT2. Each point on the curves uses the same 128 validation articles. The dashed line is the prespecified 10\% budget.}\label{fig:risk}\end{figure}
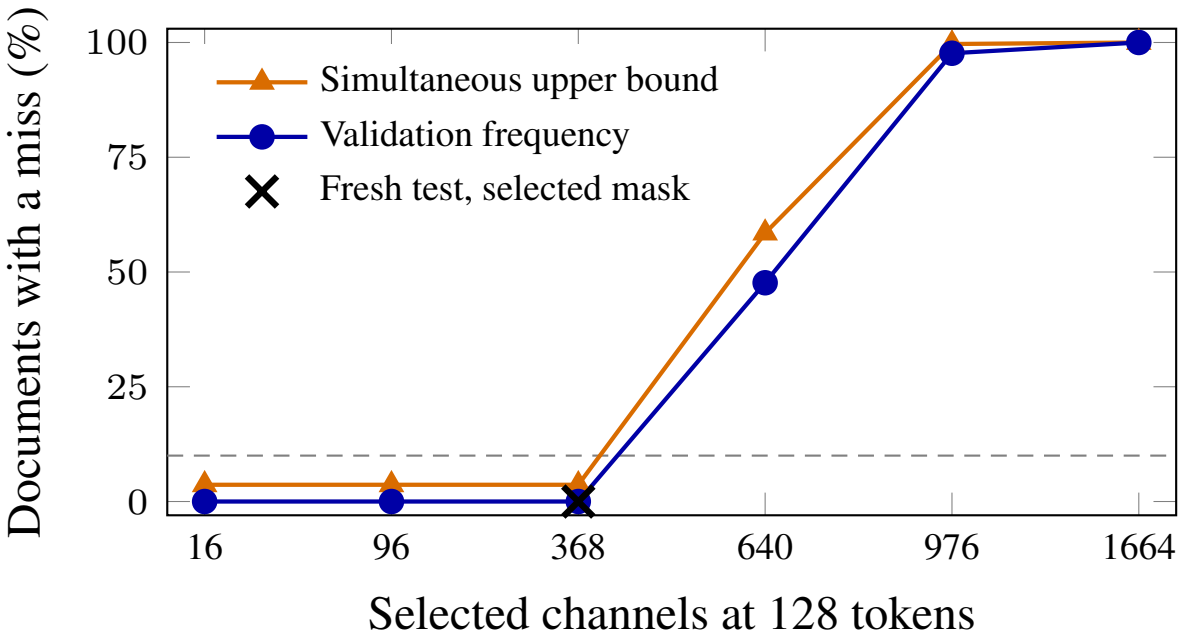

\paragraph{Independent document-level risk calibration and layout confounding.}
We freeze six nested absolute Q14 bounds (12,288 to 32,768), retain complete blocks, and audit them on $n=128$ documents drawn without replacement from $N=13{,}321$ eligible validation articles ($186.6\,\text{s}$ offline; Figure~\ref{fig:risk}). While the 1,664- and 640-channel masks miss on 128 and 61 validation documents, respectively, all three smaller masks have zero misses. Under the prespecified 10\% reliability budget, calibration selects the largest qualifying mask of 368 channels (2.00\% of logical MLP channels), giving a simultaneous 95\% upper bound of 3.65\% on validation miss rate and removing $368\cdot 128=47{,}104$ of 34,121,600 range-claim cells.

On 24 fresh test articles, all 24/24 complete without fallback and match the native integer tensor (one-sided 95\% upper bound $\approx 11.7\%$). Yet on four articles timed twice, ordinary native, matched native, and exact LUT record first-request medians of 15.00, 13.79 and 14.66 seconds, and warm medians of 14.43, 12.70 and 12.78 seconds. Against the \emph{identical permuted layout}, paired first and warm speedups are $0.986$ $[0.923,1.043]$ and $1.038$ $[0.976,1.088]$—both including parity. Against \emph{ordinary native}, the warm speedup appears to be $1.147$ $[1.114,1.213]$; attributing this gain to the lookup would confound activation lowering with physical channel layout.

\subsection{\fix{RQ3: Separating Tensor Padding from Lookup Savings}}\label{sec:rq3}

\fix{\noindent\textbf{Takeaway.} \emph{When wide activation domains limit lookup coverage, eliminating power-of-two tensor padding delivers larger, fallback-free, and bit-exact speedups. Splitting padded MLP projections and exposing dyadic vocabulary tiles as public outputs yields $1.147\times$--$1.150\times$ speedups on DistilGPT2 and $1.110\times$--$1.133\times$ on GPT-Neo at 128 tokens while keeping proof-size overhead under $0.5\%$.}}

\paragraph{What tensor padding and output placement cost.}
Both GPT-Neo and DistilGPT2 share a 50,257-word vocabulary that naive padding expands to 65,536. On the 128-token DistilGPT2 calibration graph, native execution has 35,694,464 range-claim cells. Splitting the MLP projection removes 1,572,864 cells, and exposing three dyadic vocabulary tiles (32,768, 16,384, and 2,048) as public outputs separately removes 1,835,008 cells (exactly 14,336 cells per token), reducing total cells to 32,286,592 and committed input length from 1.880 to 1.591 billion bits while keeping both commitment rectangles at $2^{16}\times 2^{15}$. Crucially, concatenating and padding the exact same vocabulary tiles \emph{inside} the proof flips the sign of the optimization, inflating range-claim cells to 40,413,056.

\paragraph{Prospective full-model latency and exactness.}
Before benchmarking a fresh 24-article CNN/DailyMail panel (eight timed twice in reversed order, 10,000 whole-article bootstrap resamples, timers including public-output reconstruction), we sealed article IDs, route rules, and choices in hash-pinned manifests. Eight validation articles vetoed both DistilGPT2 lookup masks (8/8 misses for 1,664 channels; 3/8 for 640). The frozen routes therefore retain native activations everywhere, selecting \emph{MLP + public tiles} for DistilGPT2 and \emph{Head / public tiles} for GPT-Neo.

\begin{table*}[t]\centering
\small
\caption{Prospective full-model comparison. Time pairs give native and selected seconds. Speedups are article-paired medians with 95\% bootstrap intervals. Each model and length uses the same 24 news articles for numeric checks. Eight articles have two reversed-order timed pairs.}
\label{tab:packed-primary}
\setlength{\tabcolsep}{8pt}
\begin{tabular}{lrlrrrr}\toprule
Model & Tokens & Selected route & First (s) & First speedup [95\%] & Warm (s) & Warm speedup [95\%] \\ \midrule
DistilGPT2 & 64 & MLP + public tiles & 6.97/6.40 & 1.107 [1.005, 1.181] & 5.66/5.19 & 1.143 [0.999, 1.190] \\
DistilGPT2 & 128 & MLP + public tiles & 14.53/12.92 & 1.147 [1.077, 1.214] & 13.16/11.61 & 1.150 [1.091, 1.214] \\
GPT-Neo & 64 & Head / public tiles & 2.61/2.36 & 1.075 [0.985, 1.200] & 2.35/2.11 & 1.066 [0.980, 1.213] \\
GPT-Neo & 128 & Head / public tiles & 6.03/5.33 & 1.110 [1.081, 1.186] & 5.76/4.99 & 1.133 [1.102, 1.189] \\
\bottomrule\end{tabular}\end{table*}

All four configurations preserve every logical logit and complete padded output across all 24 articles (463,168,512 logical comparisons), with proof-size changes of $+7{,}560$ and $+8{,}305$ bytes for DistilGPT2 (64 and 128 tokens) and $+159$ and $+904$ bytes for GPT-Neo—all below 0.5\% of native proof size. At 128 tokens, both models improve on both latency endpoints (Table~\ref{tab:packed-primary}): $1.147\times$/$1.150\times$ on DistilGPT2 and $1.110\times$/$1.133\times$ on GPT-Neo. At 64 tokens, the DistilGPT2 warm interval and both GPT-Neo intervals include parity. Under a post hoc family-wise one-sided sign test across all eight model--length--endpoint pairs, only the two 128-token DistilGPT2 endpoints remain significant ($8/8$ wins each, Holm-adjusted $p=0.03125$; GPT-Neo at 128 tokens achieves $7/8$ wins each, adjusted $p=0.211$). Because no selected route uses an activation lookup, these gains belong purely to physical projection layout.
\section{Scope and limitations}
Stories15M and GPT-Neo were trained on story text. The DistilGPT2 experiment changes the training corpus and tests the coverage gate on a larger model. Results are scoped to these static forward passes and this public-model backend. Its model, inputs and outputs are visible to the verifier. The measurements concern execution integrity for a public integer graph. Weight privacy, private inputs and autoregressive decoding throughput require separate experiments. The commitment-backend comparison shares a compiler and integer execution engine. The higher-capacity checkpoints, longer contexts and accelerators used in production remain outside these experiments. The proof authenticates the quantized computation. Numeric agreement can coexist with poor language modeling on a shifted corpus. At 128 tokens the 24-article news panel gives perplexities of 35.82 (float) and 35.83 (Q14) for DistilGPT2, and 5,705.71 and 5,824.87 for the story-trained GPT-Neo. The selected layouts reproduce the corresponding Q14 values. We sealed successive panels after observing earlier calibration results. Repeated exact-GELU timing and matched ablations on a fixed panel reuse its articles. The prospective layout and risk-calibration tests each use new articles. Speedups compare methods within a panel. The two widths have different test articles, so their timings do not identify a paired causal effect of width. Generalization of the geometry gate to independently trained models with eligible layers, and to contexts beyond 128 tokens, remains open.

\section{\fix{Conclusion}}\label{sec:conclusion}
\fix{Activation lookups accelerate verifiable transformer inference only when address certification, document-level fallback risk, and physical tensor layout are priced inside the complete prover. Through projection-to-lookup fusion (Proposition~1), finite-sample document-level risk calibration, and minimal-width dyadic output tiling, we isolate when lookup rewrites succeed and when they fail across Stories15M, GPT-Neo, DistilGPT2, and two commitment backends (BitZ and Akita).

Our results establish three actionable principles for verifiable ML compilers. First, lookup tables must be fused with preceding projection rescaling so that the dictionary read enforces the address bound implicitly; unfused lookups inflate whole-model range checks and commitments enough to reverse operator-level gains. Second, exact unit-grid specialization on wider models requires document-level risk control rather than per-element coverage statistics, because a single out-of-range preactivation triggers a full-request retry that erases marginal hit savings. Third, eliminating power-of-two padding via split MLP projections and public dyadic vocabulary tiles delivers consistent, bit-exact, and fallback-free speedups ($1.11\times$--$1.15\times$ at 128 tokens), and matched-layout baselines are indispensable to prevent misattributing layout gains to lookup arguments.}


\bibliography{reference}
\bibliographystyle{icml2027}

\appendix
\section{GPT-Neo repeated timings and numerical quality}\label{sec:repeat}
\paragraph{Repeated 128-token comparison.} We returned to all 24 articles of the fixed exact-GELU panel. We fixed two rounds, with independently shuffled article order, adjacent native/exact runs and reversed order on the second visit to each article. Each round assigned 12 articles to each order. The 96 fresh processes generated and verified 192 first and warm proofs. Each array contained 128 positions and 50,257 unpadded vocabulary logits at each position. All 48 article-round pairs matched the ordinary native logits over every logical output. The exact path retried 0 times. The primary estimate takes the geometric mean of the two paired speedups for each article, then the median across articles. The 95\% intervals resample the 24 whole articles 20,000 times, preserving both rounds and endpoints. Prior timings are excluded. Only the warm interval lies entirely above one. Both repetitions favor exact on 15/24 articles for first-request latency and 13/24 for warm proving. \begin{table}[t]\centering\small\caption{Repeated 128-token timings. Native and exact are median seconds. The final column gives the article-level paired speedup and bootstrap interval.}
\begin{tabular}{lrrl}\toprule & Native & Exact & Ratio [95\% CI] \\ \midrule
First & 5.611 & 5.537 & 1.024 [0.999975, 1.0441] \\
Warm & 5.361 & 5.255 & 1.035 [1.001159, 1.0591] \\ \bottomrule\end{tabular}\end{table}
\begin{figure}[t]\centering
\begin{tikzpicture}
\begin{axis}[width=\linewidth,height=4.3cm,xmin=0,xmax=25,
xtick={1,4,8,12,16,20,24},xlabel={Article in frozen panel},ylabel={Native / exact time},
tick label style={font=\scriptsize},label style={font=\footnotesize},
legend style={at={(0.5,1.05)},anchor=south,draw=none,font=\scriptsize},legend columns=2]
\addplot[gray,densely dashed,forget plot] coordinates {(0,1) (25,1)};
\addplot[only marks,mark=*,mark size=1.8pt,blue!65!black] coordinates {(0.87,1.04928) (1.87,1.01931) (2.87,0.96726) (3.87,1.01499) (4.87,1.08445) (5.87,0.92039) (6.87,1.00646) (7.87,1.20558) (8.87,1.03473) (9.87,1.07468) (10.87,0.99021) (11.87,0.98260) (12.87,1.14898) (13.87,1.06557) (14.87,0.99685) (15.87,1.02809) (16.87,1.04413) (17.87,1.03981) (18.87,1.09452) (19.87,0.99997) (20.87,0.95806) (21.87,0.94928) (22.87,1.04315) (23.87,1.01965)};\addlegendentry{First}
\addplot[only marks,mark=triangle*,mark size=1.8pt,orange!85!black] coordinates {(1.13,1.03677) (2.13,1.00983) (3.13,0.98957) (4.13,0.99065) (5.13,1.06468) (6.13,0.90668) (7.13,1.01166) (8.13,1.21047) (9.13,1.05007) (10.13,1.11257) (11.13,1.03353) (12.13,0.96735) (13.13,1.17697) (14.13,1.05999) (15.13,1.00165) (16.13,1.04146) (17.13,1.06318) (18.13,1.05515) (19.13,1.11976) (20.13,1.00484) (21.13,0.93036) (22.13,0.94686) (23.13,1.05908) (24.13,0.99057)};\addlegendentry{Warm}
\end{axis}\end{tikzpicture}
\caption{Paired speedups for each article at 128 tokens, aggregated across its two counterbalanced repetitions. Values above one favor the exact LUT.}\end{figure}
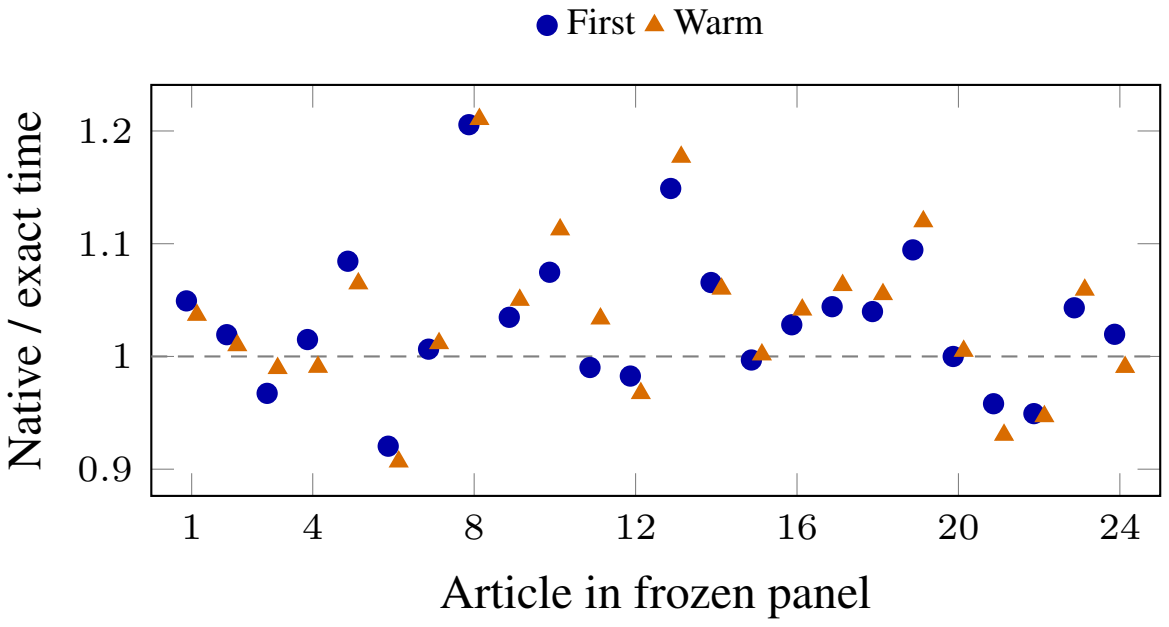

\paragraph{Where the time goes.} The uninstrumented 48 paired first requests change setup, proving and verification time by +8, -165 and -5 ms on average (exact minus native). Commitment and reduced-opening phases account for 70.5\% of ordinary native warm time at 64 tokens and 63.7\% at 128 in these profiles. A separate diagnostic traced four predetermined articles at both lengths on three graphs. The matched native graph uses the same expanded bias projection as the LUT and retains native GELU. At 128 tokens its total measured difference from ordinary native is -133 ms. Exact versus matched native changes measured warm time by -239 ms. Global range, commitment and opening work is shared. Four paired diagnostic samples describe where time changed in this run. The uninstrumented crossover supplies the speed estimate. \begin{table}[t]\centering\footnotesize\setlength{\tabcolsep}{3pt}\caption{128-token warm proof wall time in milliseconds on the four profiled articles. The final column is exact minus native. Categories are exclusive and rounded independently.}
\begin{tabular}{lrrr}\toprule Phase & Native & Exact & Change \\ \midrule
Projection and bias & 4 & 2 & -2 \\
GELU or scalar read & 152 & 45 & -106 \\
Shared range checks & 923 & 915 & -8 \\
Shared commitments & 660 & 648 & -12 \\
Reduction and BitZ opening & 2878 & 2660 & -218 \\
Model execution & 153 & 150 & -3 \\
Overlapping node owners & 41 & 8 & -33 \\
Other and unassigned & 746 & 756 & +10 \\
\midrule Total & 5555 & 5183 & -372 \\ \bottomrule\end{tabular}\end{table}\paragraph{Variation across requests.} An additional trace of the same four fixed requests used the release binary's internal BitZ spans. Projection-phase differences ranged from -928 to +229 ms (exact minus native). This phase computes column sums, samples a prime and searches for a proof-of-work nonce determined by the statement transcript. Each article and method produced byte-identical first proofs across its two uninstrumented runs. Across all 24 articles, the difference in stored search nonces correlated with the difference in mean warm time (Pearson $r=0.943$). This post hoc association describes input-dependent variation. The timer covers the full projection phase.
\paragraph{A discrete change in proof size.} We decoded every commitment slot and the complete BitZ joint-opening frame in the saved first proofs from the original ten paired articles at each length. At 64 tokens the number of committed polynomials falls from 316 to 244. Their total bit length crosses below $2^{28}$, and the backend selects a matrix with half as many rows. The number of padded columns doubles from 16,384 to 32,768. BitZ sends one 16-byte column sum for every padded column. That field grows by 262,144 bytes in every pair. The remaining fields shrink by 2,153 bytes in total, for a net increase of 259,991 bytes. At 128 tokens both layouts have 32,768 rows and columns. Column sums, queried rows and Merkle paths have identical sizes, and the full proof shrinks by 1,265 bytes. Persisted proofs and section offsets reconcile exactly.
\begin{table*}[t]
\centering\small
\caption{Quality on all 24 independent news articles. Ratios compare article MSE to ordinary native MSE against the original checkpoint. CE uses natural logarithms and PPL is perplexity.}
\begin{tabular}{rrrrrrrrr}\toprule
Tokens & Passed & Worst ratio & CE float & CE native & CE LUT & PPL float & PPL native & PPL LUT \\ \midrule
64 & 15/24 & 1.171 & 8.8139 & 8.8329 & 8.8409 & 6727.0 & 6855.9 & 6911.4 \\
128 & 18/24 & 1.112 & 8.6783 & 8.7019 & 8.7055 & 5874.1 & 6014.1 & 6035.8 \\
\bottomrule\end{tabular}
\end{table*}

\section{A boundary of residual-basis rotation}
An earlier experiment considered an orthogonal residual basis $x'=xR$ as a way to change the gate's input range. For row-vector activations, first absorb the RMSNorm gain $\gamma$ into each consuming projection. Set $W'=W\operatorname{diag}(\gamma)R$ and $\sigma(x)=\sqrt{\|x\|^2/d+\epsilon}$. Orthogonality gives $\sigma(x')=\sigma(x)$ and
\[
  \frac{xR}{\sigma(xR)}(W')^\top
  =\frac{x}{\sigma(x)}\operatorname{diag}(\gamma)W^\top.
\]
Compensating residual-output projections, embeddings and the output head propagates this equality across layers. Thus, in exact arithmetic, the compensated gate input and the RMS denominator stay fixed. Quantized projection inputs can respond to a basis change. The experiments in the main text alter the projection-to-lookup computation with a frozen grid and keep model weights fixed across timed variants, up to the documented exact bias folding, permutations and padding.

\section{Reproducing the prospective comparisons}\label{sec:reproducing}
The experiment directory contains the fixed sources and article IDs, checkpoint and graph digests, channel indices, signed table digest and execution order. The primary driver is \texttt{run\_packed\_study.sh}. The risk study and secondary commitment experiment use \texttt{risk\_packing.py} and \texttt{cross\_pcs.py}. The driver hashes the contiguous integer words of the logical tensor and of the entire $1\times L\times65{,}536$ public result. Each timed process constructs and verifies two independent proofs. Its first proof remains on disk for byte-level reconciliation. The postprocessing scripts read those files, the article-level records and locally sealed choices to check the table estimates, fallback counts and output equivalence. The 128-document risk audit treats one article as the sampling unit regardless of how many channels or positions exceed the grid.
\paragraph{DistilGPT2 geometry rule.}
On the first calibration article, a candidate had to reduce range-claim cells by at least 1\% with no increase in padded BitZ column count or matrix area. We fixed all three length choices before the held-out comparison. On the historical 64-token GPT-Neo graph this veto would forgo $1.10\times$ first and $1.12\times$ warm speedups to avoid a 0.26 MB proof increase. This trade-off motivated the rule. The alternative proved the complete bias-folded graph with native activations after a failed lookup attempt.%

\section{Isolated activation operators}\label{sec:op-appendix}
\begin{table*}[t]
\centering
\small
\setlength{\tabcolsep}{6pt}
\caption{Standalone proofs on in-domain inputs. Each cell lists native/indexed/bounded medians. The SiLU 16 control uses signed-16 permutations. Decimal kB summarize first-proof bytes.}\label{tab:op-absolute}
\begin{tabular}{llrlll}\toprule Backend & Function & Elements & First through verify (ms) & Warm prove (ms) & Proof (kB) \\ \midrule
Akita & GELU 16 & 32,768 & 2437.6 / 738.0 / 1174.4 & 688.0 / 207.5 / 585.1 & 488 / 142 / 220 \\
Akita & SiLU 15 & 32,768 & 2514.4 / 740.9 / 1489.2 & 706.5 / 206.1 / 843.0 & 488 / 142 / 296 \\
BitZ & GELU 16 & 256 & 61.8 / 19.7 / 23.3 & 24.7 / 11.9 / 15.6 & 377 / 134 / 215 \\
BitZ & GELU 16 & 4,096 & 73.0 / 25.8 / 38.3 & 35.7 / 17.0 / 28.6 & 530 / 401 / 413 \\
BitZ & GELU 16 & 32,768 & 135.3 / 60.0 / 55.6 & 93.6 / 50.0 / 42.7 & 640 / 578 / 617 \\
BitZ & SiLU 16 (control) & 256 & 95.6 / 20.2 / 22.0 & 35.7 / 13.2 / 13.5 & 377 / 134 / 215 \\
BitZ & SiLU 16 (control) & 4,096 & 110.2 / 27.6 / 32.8 & 47.5 / 19.3 / 23.0 & 530 / 401 / 413 \\
BitZ & SiLU 16 (control) & 32,768 & 199.8 / 52.2 / 64.7 & 133.1 / 40.3 / 52.8 & 640 / 578 / 617 \\
BitZ & SiLU 15 & 256 & 96.9 / 16.4 / 19.2 & 37.4 / 9.6 / 12.7 & 377 / 134 / 215 \\
BitZ & SiLU 15 & 4,096 & 108.6 / 25.4 / 32.3 & 47.6 / 16.4 / 23.1 & 530 / 401 / 414 \\
BitZ & SiLU 15 & 32,768 & 163.8 / 56.6 / 54.3 & 98.9 / 47.1 / 43.6 & 640 / 578 / 617 \\
\bottomrule\end{tabular}\end{table*}
\begin{table}[t]\centering\small\setlength{\tabcolsep}{2.4pt}
\caption{Single-core Q14 forward kernels on in-domain inputs (ns/element). Each mode uses the same preallocated output buffer. Native uses the Atlas correction table plus ReLU.}\label{tab:op-cpu}
\begin{tabular}{lrrrr}\toprule Function & Elements & Native & Indexed & Bounded \\ \midrule
GELU 16 & 256 & 1.32 & 0.30 & 0.73 \\
GELU 16 & 4,096 & 1.34 & 0.24 & 0.72 \\
GELU 16 & 32,768 & 1.36 & 0.24 & 0.72 \\
SiLU 15 & 256 & 1.34 & 0.30 & 0.73 \\
SiLU 15 & 4,096 & 1.33 & 0.24 & 0.72 \\
SiLU 15 & 32,768 & 1.38 & 0.24 & 0.73 \\
SiLU 16 (control) & 256 & 1.34 & 0.30 & 0.73 \\
SiLU 16 (control) & 4,096 & 1.38 & 0.30 & 0.81 \\
SiLU 16 (control) & 32,768 & 1.38 & 0.41 & 0.81 \\
\bottomrule\end{tabular}\end{table}

\begin{table}[t]\centering\small\setlength{\tabcolsep}{5pt}
\caption{Equal-function 15-bit SiLU. Ratios compare native evaluation at the clamped midpoint to the saturating table on the same raw input. First includes initialization and verification. Warm measures CPU execution or proof generation. Its interval resamples the eight articles.}\label{tab:op-matched}
\begin{tabular}{lrrrl}\toprule Backend & Elements & First & Warm & Warm 95\% interval \\ \midrule
CPU & 256 & -- & 2.17 & [2.13, 2.19] \\
CPU & 4,096 & -- & 2.16 & [2.14, 2.18] \\
CPU & 32,768 & -- & 2.18 & [2.17, 2.20] \\
BitZ & 256 & 4.17 & 2.30 & [1.75, 2.49] \\
BitZ & 4,096 & 2.77 & 1.84 & [1.19, 2.31] \\
BitZ & 32,768 & 2.29 & 1.97 & [1.58, 2.27] \\
Akita & 32,768 & 1.43 & 1.37 & [1.36, 1.37] \\
\bottomrule\end{tabular}\end{table}
We extract the first feed-forward preactivation tensor and its native integer output from each model's original 128-token graph. We use the first eight historical test articles from each model's end-to-end panel, remove the backend's padded channels, and flatten token by token. Prefixes have 256, 4,096 and 32,768 scalar elements. A separate SiLU control uses eight seeded permutations of the signed 16-bit integers at those sizes. It tests the exact unit grid on controlled inputs. We exhaustively compare each dictionary with the native activation on every represented center before timing. The first-layer prefixes characterize operator inputs on these panels. They do not estimate model-wide domain coverage.

All proof graphs have one public input and one public output. Native evaluates the Atlas integer activation on $x$. Indexed reads from a precomputed public address $a$. Its verifier authenticates $T[a]$ and has no public claim relating $a$ to $x$. Bounded takes $x$, proves the power-of-two quotient when the grid step exceeds one, adds the offset, and uses the dictionary read to enforce the address domain. A bounded proof can succeed only when every address lies in the table. A separate full-domain control handles out-of-range inputs by proving an explicit clamp. At 32,768 GELU elements its warm speedups over native were $0.49\times$ on BitZ and $0.21\times$ on Akita. The artifact includes measurements for all four timed methods. On Stories15M the table uses the original 15-bit SiLU dictionary with step 16. For the separate equal-function SiLU comparison (Table~\ref{tab:op-matched}), both graphs compute the same clamped address from raw $x$. One reconstructs the midpoint $16a-262{,}136$ and evaluates native SiLU there. The other reads the checked dictionary. This gives identical output semantics even outside the nominal grid.

Each backend, tensor size and input block receives two reversed-order timed rounds, with method positions balanced across blocks. Every fresh process reads its tensor, constructs the graph, loads and checks any dictionary, initializes the prover, and verifies the first proof. Warm time covers a new proof with reused preprocessing. The harness verifies its output, compares all output words against the reference, and rejects a separately modified public output. Offline extraction and harness checks occur outside the reported timers. Absolute times aggregate the two rounds within each block before taking the median across blocks. Speedups aggregate paired ratios in the same order. The descriptive 95\% intervals resample the eight whole articles or seeds 10,000 times.

At the largest tensor size, the eight articles give 262,144 values per model. All inputs lie in their respective grids. GELU agrees with native at every value. For 15-bit SiLU, 226,649 outputs differ from the native result evaluated at the original input. The largest absolute difference is nine Q14 units ($9/16{,}384$). Both midpoint implementations yield the same output word for every value.

The first-request comparison includes each implementation's table policy. Atlas generates its native correction table on first use in a process and shares it across subsequent uses. Our dictionary is generated offline and checked on load. Warm proofs reuse this setup. Timing starts inside the new process before reading the vector. The OS file cache is uncontrolled.

The CPU measurement uses tight single-core loops with tables loaded and an output buffer allocated before timing. Native computes $\max(x,0)$ plus the Atlas correction-table value. Indexed receives precomputed addresses. Bounded generates the address at each read. We run eight warmup iterations, then measure $2^{22}$ scalar evaluations per mode and block, checking the resulting vector against the same reference as the proof experiment. These measurements exclude proof work, graph dispatch and tensor allocation.

\end{document}